\documentclass[10pt,twocolumn,letterpaper]{article}

\usepackage[pagenumbers]{cvpr}      

\usepackage{cuted} 

\usepackage{currfile} 

\usepackage{caption} 

\usepackage{algorithm}
\usepackage{algpseudocode}
\usepackage{fvextra}
\DeclareUnicodeCharacter{03A3}{\ensuremath{\Sigma}}
\DeclareUnicodeCharacter{03C0}{\ensuremath{\pi}}

\definecolor{cvprblue}{rgb}{0.21,0.49,0.74}
\usepackage[pagebackref,breaklinks,colorlinks,allcolors=cvprblue]{hyperref}

\title{WorldMax: Agentic Long Video Generation from a Code World}

\author{
Renhua Ding\textsuperscript{1,2}$^{*}$,
Jingwen Zhang\textsuperscript{3,2}$^{*}$,
Xiao Yang\textsuperscript{2},
Kun He\textsuperscript{1},
Zhengwei Fang\textsuperscript{2},
Kang Zhao\textsuperscript{2} \\
\\[-0.5em]
\parbox{\dimexpr\textwidth-2\tabcolsep\relax}{\centering
\mbox{\textsuperscript{1} Huazhong University of Science and Technology}\\
\textsuperscript{2} Dept. of Comp. Sci. and Tech., Institute for AI, Tsinghua-Bosch Joint ML Center, THBI Lab, BNRist Center, Tsinghua University\\ \mbox{\textsuperscript{3} Xidian University} \\
\texttt{renhua@hust.edu.cn},
\texttt{yangxiao19@tsinghua.org.cn}}
}

\begin{document}
\maketitle
{\let\thefootnote\relax\footnotetext{$^{*}$Equal contribution.}}

\begin{abstract}
Long-form video generation holds immense promise for automated filmmaking. However, existing pipelines propagate cross-shot state primarily through generated visual frames, struggling to maintain coherent 3D world evolution across shots, and their parallel scheduling relies on shot dependencies heuristically inferred from text. We present \textbf{WorldMax}, a multi-agent framework that automates long-form video generation from script writing and world construction to shot planning and video synthesis with a persistent, executable code world. Our systematic exploration shows that coarse proxy videos suffice to convey precise geometric and kinematic constraints, while other information, such as detailed static appearance and semantic actions, can be conveyed through reference images and text. Based on these findings, we design specialized agent skills for this tri-channel division of labor. Furthermore, WorldMax deterministically derives shot dependencies from shared visible foreground content in the 3D scene. Shots separated by low-overlap cuts can be generated in parallel, while higher-overlap cuts require sequential generation with the preceding shot’s last frame serving as an appearance reference. Experiments on ViMax-Bench show that WorldMax outperforms existing methods in long-horizon consistency, scheduling efficiency, and video quality. The code will be released at \url{https://github.com/jankinf/WorldMax}
\end{abstract}

\section{Introduction}
\label{sec:intro}

Text-to-video diffusion models now synthesize individual clips with high visual fidelity \cite{sora,wan}, support control over camera trajectories and reference appearance \cite{veo}, and generate complex audiovisual scenes \cite{seedance}. Yet producing a coherent multi-shot film requires more than generating visually compelling clips. Across shots, characters should retain their identities, scene geometry should remain consistent under viewpoint changes, and object states and motion should follow the narrative timeline. A clip can therefore be visually convincing in isolation while remaining spatially or temporally inconsistent with the rest of the film.

\begin{figure*}[t]
    \centering
    \includegraphics[width=\textwidth]{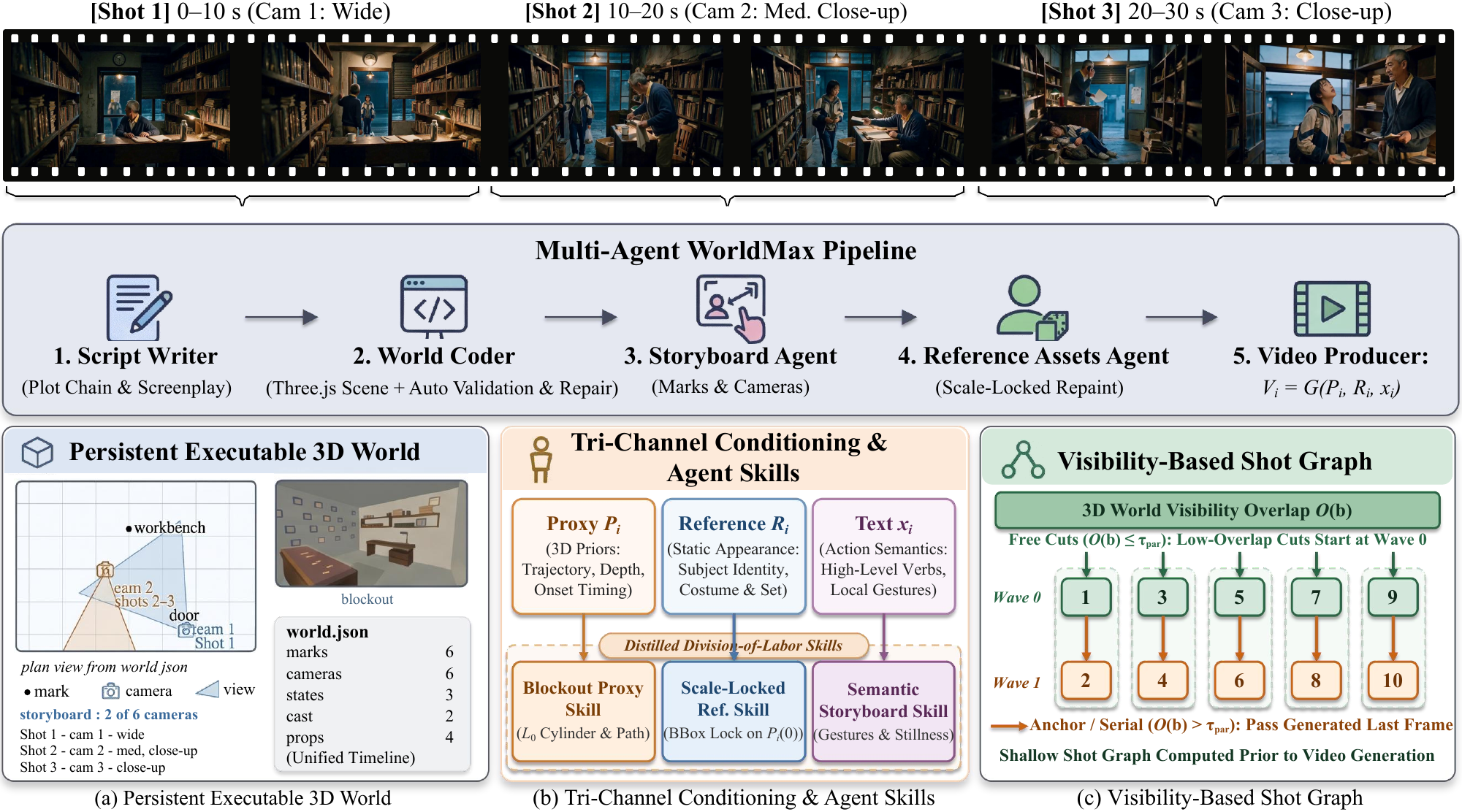}
    \caption{\textbf{Overview of WorldMax.} 
    \textbf{Top:} Consecutive shots from a generated 30\,s film maintaining consistent character identity and 3D scene geometry across cuts. 
    \textbf{Middle:} Five file-communicating agents construct and validate the executable 3D world, stage shots, repaint scale-locked references, and synthesize shots in fixed-duration windows via $V_i = G(P_i, R_i, x_i)$. 
    \textbf{Bottom:} Our three core components: (a) a persistent executable Three.js world (\texttt{world.json}), (b) tri-channel conditioning distilled into specialized agent skills, and (c) a visibility-based shot dependency graph ($O(b)$) that executes low-overlap \emph{free} cuts concurrently in shallow waves while ordering entity-sharing boundaries via cross-shot appearance anchors.}
    \label{fig:teaser}
\end{figure*}

Existing frameworks address these challenges through narrative planning, visual memory, and coordinated generation. LLMs and autonomous agents organize scripts, layouts, and filmmaking roles \cite{videodirectorgpt,movieagent}, while hierarchical, memory-augmented, and holistic approaches~\cite{moviedreamer,storymem,holocine} coordinate synthesis across shots. Despite these advances, many pipelines carry cross-shot context through generated frames rather than an explicit world state. These frames provide visual references but do not explicitly expose the underlying 3D layout, object states, and timing for independent querying and editing. Structural controls over cameras, motion, and spatial layout \cite{cameractrl,motionctrl,controlnet}, as well as multi-view regularization \cite{epipolar}, improve individual aspects of generation but do not by themselves establish a persistent world shared across shots.

Cross-shot generation also requires deciding which shots can be synthesized in parallel and which depend on earlier outputs. ViMax \cite{vimax}, for example, infers a camera tree from textual shot descriptions and passes generated frames along its dependencies. This enables parallel generation across branches, but the inferred dependencies are not directly grounded in scene geometry and visibility. More generally, propagating visual references introduces sequential dependencies, while clip extension and transition synthesis provide additional mechanisms for connecting generated segments \cite{streamingt2v,seine}. These approaches motivate a shared representation that supports both cross-shot state maintenance and explicit reasoning about generation dependencies.

We address these challenges with a persistent, executable 3D code world. Clip-level code video models~\cite{cvm} combine program-defined geometry and motion with generative appearance synthesis; extending this approach to a multi-shot film requires maintaining world state across cuts and coordinating generation across viewpoints and time. We present \textbf{WorldMax} (Fig.~\ref{fig:teaser}), a multi-agent framework that automates long-form video generation from script writing and world construction to shot planning and video synthesis. Its agents construct and verify a shared world, stage shots along a unified timeline, and derive proxy videos, reference images, and text prompts to guide a video generator. The same world also provides the visibility information used to determine inter-shot generation dependencies.

A central question is what information the proxy video needs to convey. Does effective guidance require detailed 3D assets and articulated actions, or can reference images and text provide much of this information? Our systematic exploration shows that information such as detailed static appearance and semantic actions can be conveyed through reference images and text, whereas precise geometric and kinematic constraints are not reliably enforced by these inputs alone. Coarse 3D proxies provide the missing guidance: simple cylinder-based representations perform comparably to articulated block figures on the geometric and motion measurements in our controlled study. This finding supports a complementary division of labor among proxy videos, reference images, and text, rather than requiring every visual detail or action to be modeled in 3D. Maintaining spatial alignment between reference images and proxies is also important, since changes in subject scale can undermine the intended geometry. We translate these findings into specialized agent skills for world construction, reference generation, and action specification, reducing world-authoring time by $43\%$ relative to task-only instructions in our controlled comparison.

The shared world also supports deterministic dependency scheduling (Fig.~\ref{fig:teaser}(c)). Rather than inferring dependencies from textual descriptions, WorldMax measures how much visible foreground content adjacent shots share across a cut. Low-overlap cuts release the successor shot from dependence on its predecessor, allowing generation to proceed in parallel. For higher-overlap cuts, the successor is generated after its predecessor and receives the predecessor's last frame as an appearance reference, together with its own proxy and reference images. This preserves the successor's intended viewpoint and motion while helping maintain appearance consistency across the cut. When low-overlap cuts are frequent, the resulting dependency graph permits greater parallelism. On 10 randomly sampled benchmark stories, WorldMax attains higher global consistency than the ViMax camera-tree schedule while issuing 47\% fewer video-model calls, since it needs no transition clips.

Our primary contributions are threefold:
\begin{itemize}
  \item \textbf{World-Grounded Long-Form Video Generation.}
  We introduce WorldMax, a multi-agent framework that maintains a persistent, executable 3D world to support automated multi-shot video generation, using shared scene state and timing to guide synthesis across shots.

  \item \textbf{Proxy Information Requirements and Agent Skills.}
  We systematically investigate the complementary roles of proxy videos, reference images, and text, showing that coarse proxies suffice to convey precise geometric and kinematic constraints without complex articulated modeling. We translate these findings into specialized agent skills that reduce world-authoring effort.

  \item \textbf{Visibility-Based Dependency Scheduling.}
  We develop a deterministic scheduling algorithm that derives shot dependencies from visible foreground overlap in the shared world, enabling parallel generation across low-overlap cuts and using predecessor-frame references to support appearance consistency across higher-overlap cuts.
\end{itemize}
\section{Related Work}
\label{sec:related}

\paragraph{Long-form video generation.}
Streaming and frequency-domain methods extend short-clip synthesis over time \cite{streamingt2v,freelong}, while transition models generate bridging frames between given shots \cite{seine}.
For multi-shot narratives, shared attention and reference conditioning preserve visual context \cite{storydiffusion,iclora,consist}, storyboard keyframes anchor individual shots \cite{stage}, and holistic architectures synthesize multiple shots jointly \cite{holocine}.
Memory-based methods retain earlier frames or entity-specific representations to condition subsequent shots \cite{storymem,videomemory}.
Across all these paradigms, cross-shot state is coordinated exclusively through generated pixels or latent tokens: 3D spatial geometry and timing remain implicitly entangled in 2D samples, regions unobservable in prior views must be hallucinated anew, and passing visual state across cuts induces sequential dependencies.
In contrast, WorldMax maintains scene state in a persistent executable 3D world, decoupling cross-shot spatial continuity from generated pixels.

\paragraph{Agentic film production.}
Agentic systems coordinate filmmaking through script and layout planning \cite{videodirectorgpt,movieagent}, candidate clip evaluation \cite{animaker}, and specialized production roles \cite{mavis,filmaster,storyagent}.
FilmAgent stages cinematography in virtual 3D spaces \cite{filmagent}, while hierarchical systems pair autoregressive planners with diffusion renderers for long-horizon narrative planning \cite{moviedreamer,videoauteur}.
Closest to our scheduling analysis, ViMax explicitly models cross-shot dependencies by inferring a camera tree from textual shot descriptions and propagating generated frames from parent to child cameras \cite{vimax}.
However, inferring spatial dependencies from prose is heuristic, and traversing this camera tree restricts parallelism by expending a sequential video generation along every dependency edge.
WorldMax eliminates heuristic tree construction by computing 3D entity visibility overlap via frustum projection and occlusion raycasting in the shared world, replacing deep camera trees with shallow execution waves when foreground overlap is sparse and serializing only entity-sharing cuts.

\paragraph{Programmatic scenes and structural conditioning.}
Code Video Model~\cite{cvm} combines program-defined 3D geometry and motion with generative appearance synthesis.
While this executable representation supports direct editing and tracks scene evolution beyond the active camera view, it operates on isolated clips, and two separately authored programs offer no guarantee of repainting into a coherent visual world across cuts.
Related scene-authoring agents construct static 3D environments through code \cite{scenecraft}, whereas code world models learn to predict abstract program execution \cite{cwm} rather than rendering scene programs to guide video synthesis.
Structural guidance can also be injected through spatial adapters \cite{controlnet}, camera trajectories \cite{cameractrl}, object motion controllers \cite{motionctrl}, or geometric training regularizers \cite{epipolar}, yet these mechanisms condition individual clips in isolation without maintaining a shared world state across cuts.
WorldMax extends programmatic conditioning to multi-shot filmmaking, establishing a principled tri-channel contract across rendered blockout proxies, scale-locked references, and structured prompts.

\section{Method}
\label{sec:method}

\subsection{Overview and Formulation}
\label{sec:overview}

We formulate a long-form film as a sequence of shots $s_1,\dots,s_N$. Each shot is synthesized in one or more temporal \emph{windows} of length $T$ (a single window per shot by default, where window index $i$ aligns with shot index $k$, or sequential intra-shot windows for longer durations). Each window $i$ is generated by a reference-to-video diffusion model $G$:
\begin{equation}
  V_i = G(P_i, R_i, x_i),
  \label{eq:clip}
\end{equation}
conditioned on a rendered 3D blockout \emph{proxy} $P_i$, a multi-image \emph{reference package} $R_i$, and a structured prompt $x_i$.

Rather than chaining generated pixels across cuts, WorldMax derives all three inputs from a persistent, executable 3D world $W=(M,\mathcal{L},\mathcal{C},\mathcal{E},\Sigma)$, comprising Three.js scene modules $M$, non-overlapping locations $\mathcal{L}$ with spatial marks, registered cameras $\mathcal{C}$, real-scale characters and props $\mathcal{E}$, and a state schedule $\Sigma(t)$ governing switchable states and lighting across film time $t$. Over window $[t_i, t_i+T]$, the proxy $P_i$ is rendered deterministically from camera trajectory $\pi_i(t)$ and blocked motion $a_i(t)$:
\begin{equation}
  P_i = \mathrm{Render}\bigl(W, \Sigma(t), \pi_i(t), a_i(t)\bigr), \quad t\in[t_i,t_i+T].
  \label{eq:proxy}
\end{equation}
To prevent identity drift across cuts, $R_i$ pairs a photorealistic starting frame---repainted from $P_i(0)$ using a canonical asset library $\mathrm{Lib}(W)$ photographed from $W$---with $2\times2$ identity contact sheets $\mathrm{Sheets}_i(\mathrm{Lib}(W))$ of visible entities. When the incoming cut is ordered (Sec.~\ref{sec:dag}), the predecessor's generated last frame $A_i=\mathrm{LastFrame}(V_{i-1})$ is attached first as an additional reference image:
\begin{equation}
  R_i =
  \begin{cases}
    \{A_i\}\cup R_i^{0}, & \text{ordered cut},\\[2pt]
    R_i^{0}, & \text{otherwise},
  \end{cases}
  \label{eq:ref}
\end{equation}
where $R_i^{0}=\{\mathrm{Paint}(P_i(0),\mathrm{Lib}(W)),\ \mathrm{Sheets}_i(\mathrm{Lib}(W))\}$. The prompt $x_i$ then states the role of $A_i$: at a $\textsf{serial}$ cut it requires the opening frame to continue $A_i$; at an $\textsf{anchor}$ cut it asks for appearance consistency only, so the shot keeps its own intended framing. For multi-window shots, the opening window uses Eq.~\eqref{eq:ref}, while subsequent windows within the same shot continue directly from the preceding window's generated last frame alongside $\mathrm{Sheets}_i(\mathrm{Lib}(W))$. Below, we establish what information $P_i$ must encode (Sec.~\ref{sec:proxy}), derive our visibility-based shot scheduler from $W$ (Sec.~\ref{sec:dag}), and detail the five-agent collaborative pipeline (Sec.~\ref{sec:impl}).

\subsection{Tri-Channel Conditioning and Agent Skills}
\label{sec:proxy}

\begin{figure*}[t]
\centering
\includegraphics[width=0.98\linewidth]{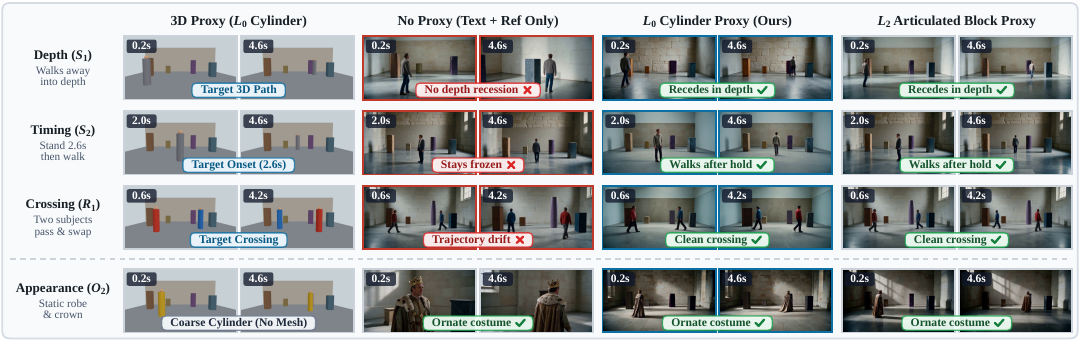}
\caption{\textbf{Controlled ablation on conditioning channels} (quantitative metrics in Table~\ref{tab:rules}). \textbf{Top ($S_1, S_2, R_1$):} Holding the explicit prompt and random seed fixed, omitting the proxy fails to enforce perspective depth recession, delayed motion onset, and two-subject crossing, whereas a coarse cylinder proxy ($L_0$) restores these 3D priors on par with an articulated block figure ($L_2$). \textbf{Bottom ($O_2$):} Intricate static appearance (embroidered robe, fur cloak, and gold crown) is faithfully synthesized from the scale-locked reference image across all conditions without requiring detailed 3D mesh modeling or leaking cylindrical proxy geometry.}
\label{fig:proxy}
\end{figure*}

Authoring detailed 3D assets is costly for coding agents, yet diffusion denoising overwrites fine surface geometry. Let $\mathcal{A}$ denote the cinematic attributes governing a shot. An attribute $a \in \mathcal{A}$ requires the geometric proxy if omitting $P_i$ degrades its realization while holding $R_i$ and $x_i$ fixed. Our controlled study across 13 diagnostic 3D scenes ($58$ clips total; Table~\ref{tab:rules} and Fig.~\ref{fig:proxy}) establishes a clear tri-channel division of labor:
\begin{equation}
  c(a)=
  \begin{cases}
    P, & \text{3D geometric and kinematic priors},\\
    R, & \text{intricate static appearance},\\
    x, & \text{high-level and local action semantics}.
  \end{cases}
  \label{eq:channels}
\end{equation}

\paragraph{Controlled ablation on geometric priors.}
We stage diagnostic scenes with ground-truth camera extrinsics, projected 2D boxes, and foot contact coordinates. Holding the denoising schedule, seed, and numerically explicit prompts fixed, we vary only the proxy applied during early denoising steps: no proxy ($N$), a real-scale cylinder with a head sphere ($L_0$), or an articulated block figure ($L_2$). As shown in Table~\ref{tab:rules} and Fig.~\ref{fig:proxy}, text prompts alone do not reliably enforce 3D geometric and kinematic priors: without a proxy, diagonal walks fail to recede in depth ($S_1$), delayed walks remain frozen ($S_2$), and two-subject crossing ($R_1$) and camera push-in ($C_1$) exhibit larger tracking errors. Across all kinematic metrics, the featureless cylinder $L_0$ performs comparably to the articulated figure $L_2$, confirming that coarse 3D volume occupancy and root trajectories suffice without articulated limb modeling.

\paragraph{Appearance, local gestures, and driven props.}
Conversely, intricate static appearance (embroidered robes, fur cloaks, crowns, and reliefs; $O_1, O_2$) and coarse semantic actions (turning around $A_1$, sitting down $A_2$) succeed across all conditions ($100\%$ VLM pass rate), confirming that $R_i$ and $x_i$ suffice for static detail and high-level semantics without leaking cylindrical proxy geometry. Local limb gestures require explicit text: when the $L_2$ proxy swings an arm overhead ($F_2$), a generic prompt yields stationary arms ($0\%$) whereas an explicit waving prompt succeeds ($100\%$). For interactive props ($F_1$, lifting a cup), animating the prop's bounding box in $P_i$ raises realization under generic prompts from $0\%$ to $67\%$, motivating prop trajectories in $P_i$ paired with verb-object bindings in $x_i$.

\begin{table}[t]
\centering
\scriptsize
\setlength{\tabcolsep}{5pt}
\begin{tabular}{@{}llcccc@{}}
\toprule
Scene & Metric & No Proxy & Cyl.\ ($L_0$) & Block ($L_2$) & Truth \\
\midrule
\multicolumn{6}{@{}l}{\emph{3D Geometric \& Kinematic Priors}} \\
$S_1$ Depth & depth $r_y \uparrow$ & $-0.01$ & \textbf{0.98} & 0.97 & 1.00 \\
$S_1$ Depth & foot err.\ $\downarrow$ & 0.30 & \textbf{0.02} & 0.04 & 0.00 \\
$S_2$ Timing & onset (s) & -- & \textbf{2.90} & 2.98 & 2.62 \\
$R_1$ Cross & 2-subj.\ $r \uparrow$ & 0.81 & \textbf{1.00} & 0.97 & 1.00 \\
$R_1$ Cross & foot err.\ $\downarrow$ & 0.06 & \textbf{0.01} & \textbf{0.01} & 0.00 \\
$C_1$ Dolly & cam.\ amp. & 1.15 & \textbf{0.94} & 0.95 & 1.00 \\
\midrule
\multicolumn{6}{@{}l}{\emph{Appearance, Semantics \& Scale-Lock Stability}} \\
$O_{1,2}, A_{1,2}$ & dress/act.\ $\uparrow$ & 100\% & \textbf{100\%} & 100\% & 100\% \\
$F_2$ Wave & gen./exp.\ $x_i$ & --/100\% & \textbf{0\%/100\%} & 0\%/100\% & 100\% \\
$F_1$ Prop & gen./exp.\ $x_i$ & --/100\% & 0\%/100\% & \textbf{67\%/100\%} & 100\% \\
All clips & divergence $\downarrow$ & \multicolumn{3}{c}{34.7\% (unlk.) $\to$ \textbf{0.0\% (lkd.)}} & 0.0\% \\
\bottomrule
\end{tabular}
\caption{\textbf{Controlled ablation across conditioning channels.} Top: omitting the proxy ($N$) degrades perspective depth ($S_1$), motion onset ($S_2$), two-subject crossing ($R_1$), and camera travel ($C_1$), whereas a real-scale cylinder ($L_0$) matches an articulated block figure ($L_2$). Bottom: static appearance ($O_{1,2}$) and coarse actions ($A_{1,2}$) succeed without proxy geometry, local hand gestures ($F_2$) require explicit text $x_i$, driven prop boxes ($F_1$) aid object interaction, and bounding-box scale locking eliminates clip divergence.}
\label{tab:rules}
\end{table}

\paragraph{Scale-locked alignment and agent skills.}
When repainting $P_i(0)$, unconstrained image generators bias distant subjects toward portrait proportions (up to $2.8\times$ proxy height), shifting ground contact and causing $34.7\%$ ($17/49$) of clips to diverge. Enforcing \emph{scale-locking}---verifying and repainting $R_i$ until subject height ratios fall within $[0.98, 1.10]$ and foot contact aligns within $3\%$---eliminates divergence ($0.0\%$ across $58$ clips; Table~\ref{tab:rules}). In practice, we also include explicit stillness cues in $x_i$ for stationary shots to discourage spontaneous camera drift, while omitting numerical motion quantities from $x_i$ to avoid conflicting with $P_i$. We distill this contract into three agent skills:
(i) \textbf{Blockout and Continuity Skills} direct the World Coder to build non-overlapping locations with switchable states and program 3D trajectories, motion onsets, camera paths, and driven props using real-scale $L_0$ cylinders and primitive boxes;
(ii) a \textbf{Scale-Locked Reference Skill} instructs the Reference Assets Agent to synthesize appearance from $\mathrm{Lib}(W)$ while locking bounding boxes and foot contact to $P_i(0)$; and
(iii) a \textbf{Semantic Storyboard Skill} constrains the Storyboard Agent to stage shots on registered marks and cameras while specifying local gestures, verb-object bindings, and stillness cues in $x_i$.

\subsection{Visibility-Based Dependency Scheduling}
\label{sec:dag}

Rather than inferring a heuristic camera tree from prose \cite{vimax}---which lacks 3D occlusion awareness and serializes execution along tree edges (Fig.~\ref{fig:teaser}(c))---WorldMax determines inter-shot dependencies directly from the executable blockout world by evaluating whether two adjacent shots share \emph{prominent visible entities} across the cut.

\paragraph{Boundary entity overlap.}
Each registered entity $e\in\mathcal{E}$ carries a category $\kappa(e)\in\{\textsf{chr},\textsf{prop},\textsf{str},\textsf{loc}\}$ and a 3D bounding box $\mathcal{B}_e$. At film time $t$ in shot $s$ under camera pose $\pi_s(t)$, the scene runtime evaluates an unoccluded visibility indicator $v_s(e,t)\in\{0,1\}$ (via active-state checking and camera-to-box raycasting against scene geometry) together with the projected bounding-box screen coverage $\alpha_s(e,t)$ over image plane $\Omega$:
\begin{equation}
  \alpha_s(e,t)=v_s(e,t)\cdot\frac{\bigl|\,\Pi_{\pi_s(t)}(\mathcal{B}_e)\cap \Omega\,\bigr|}{|\Omega|}.
  \label{eq:visible}
\end{equation}
We uniformly sample $M$ timestamps over the final second $I^{-}_{s}$ of predecessor shot $s$ and initial second $I^{+}_{a}$ of successor shot $a$ to collect visible boundary entity sets $\mathcal{E}^{-}_{s}$ and $\mathcal{E}^{+}_{a}$ (retaining entities with $v_s(e,t)=1$ in at least $20\%$ of boundary samples). The \emph{boundary entity overlap} $O(b)\in[0,1]$ across cut $b=(s,a)$ is the prominence-weighted Jaccard index:
\begin{equation}
  O(b) =
  \frac{\displaystyle\sum_{e\in\mathcal{E}^{-}_{s}\cap\mathcal{E}^{+}_{a}} w(e)}
       {\displaystyle\sum_{e\in\mathcal{E}^{-}_{s}\cup\mathcal{E}^{+}_{a}} w(e)},
  \label{eq:overlap}
\end{equation}
where the prominence weight $w(e)$ increases monotonically with maximum boundary screen coverage $\bar\alpha(e)$ and prioritizes foreground categories ($\textsf{chr} > \textsf{prop} > \textsf{str} > \textsf{loc}$).

\paragraph{Scheduling modes and execution waves.}
Given visibility thresholds $\tau_{\mathrm{par}} < \tau_{\mathrm{ser}}$, each cut $b=(s,a)$ is classified into one of three boundary modes prior to video synthesis:
\begin{equation}
  m(b)=
  \begin{cases}
    \textsf{parallel}, & O(b)\le\tau_{\mathrm{par}},\\[2pt]
    \textsf{anchor}, & \tau_{\mathrm{par}}<O(b)<\tau_{\mathrm{ser}},\\[2pt]
    \textsf{serial}, & O(b)\ge\tau_{\mathrm{ser}}.
  \end{cases}
  \label{eq:modes}
\end{equation}
For $\textsf{parallel}$ boundaries ($O(b)\le\tau_{\mathrm{par}}$), $s$ and $a$ share negligible foreground entities and have no inter-shot dependency, allowing $a$ to execute concurrently without waiting for $s$. For entity-sharing boundaries ($O(b)>\tau_{\mathrm{par}}$), $a$ is ordered after $s$ and receives $s$'s generated last frame $A_a=\mathrm{LastFrame}(V_s)$ as an additional reference image; the prompt distinguishes the two regimes. At an $\textsf{anchor}$ boundary, the prompt asks $A_a$ to constrain appearance only, leaving $a$'s camera pose, framing and motion to its own proxy $P_a$ and repainted first frame, so the intended new composition survives the cut. At a $\textsf{serial}$ boundary, the prompt requires $a$'s opening frame to continue $A_a$, giving a first-frame alignment across the cut. This is the stronger instruction for high-overlap viewpoint changes (e.g., wide-to-close-up), where a newly composed opening frame would otherwise re-invent the primary character; the anchor wording is sufficient when the cut shares background and set dressing but not the dominant subject. Letting $b_{k-1}=(s_{k-1},s_k)$, we assign each shot $s_k$ its topological wave index $L(s_k)$ in the shot dependency graph:
\begin{equation}
  L(s_k) =
  \begin{cases}
    L(s_{k-1}) + 1, & k > 1 \wedge O(b_{k-1}) > \tau_{\mathrm{par}},\\[2pt]
    0, & \text{otherwise},
  \end{cases}
  \label{eq:makespan}
\end{equation}
which partitions shots into execution waves $W_\ell=\{s_k : L(s_k)=\ell\}$. Every $\textsf{parallel}$ cut starts a new dependency chain at wave $0$ (e.g., yielding wave indices $(0,1,0,1)$ when $s_2 \to s_3$ is $\textsf{parallel}$; Fig.~\ref{fig:teaser}(c)), enabling all shots within the same wave $W_\ell$ to execute concurrently (with any multi-window shot continuing sequentially across its internal windows) and producing shallow schedules whenever foreground overlap is sparse.

\subsection{Multi-Agent Collaboration and Verification}
\label{sec:impl}

WorldMax coordinates five agents through a shared artifact workspace (\texttt{world.json}, \texttt{screenplay.json}, and \texttt{storyboard.json}) coupled with closed-loop verification (Fig.~\ref{fig:teaser}, middle):
\begin{itemize}
  \item \textbf{Script Writer} expands the user premise into a causal plot chain, entity registries $\mathcal{E}\cup\mathcal{L}$, and a screenplay with environmental state transitions $\Sigma(t)$.
  \item \textbf{World Coder} operates in two phases under the Blockout and Continuity Skills: first constructing the persistent Three.js world $W$ with locations, standing marks, and cameras $\mathcal{C}$, and later programming per-shot trajectories $a_k(t)$ and camera paths $\pi_k(t)$ in isolated snapshots of $W$ (inheriting terminal entity poses across same-location cuts) to render $P_k$.
  \item \textbf{Storyboard Agent} decomposes the screenplay into timed shots under the Semantic Storyboard Skill, binding subjects to registered marks and cameras while authoring structured prompts $x_k$.
  \item \textbf{Reference Assets Agent} photographs canonical entity views from $W$ to build $\mathrm{Lib}(W)$ and synthesizes scale-locked starting frames and $2\times2$ identity sheets $R_k$ under the Scale-Locked Reference Skill.
  \item \textbf{Video Producer} evaluates boundary overlap $O(b)$, schedules shots into waves $W_\ell$, invokes $G(P_k, R_k, x_k)$ with boundary anchors $A_k$, and assembles the film.
\end{itemize}

\paragraph{Closed-loop verification.}
To prevent geometric errors from propagating into video synthesis, every generated world and shot program undergoes up to $R$ automated repair rounds combining: (i) a deterministic \emph{geometric probe} checking bounding-box collisions, ground contact, and frustum visibility in the Three.js runtime; (ii) an \emph{LLM code audit} against the Blockout and Continuity Skills; and (iii) a \emph{VLM visual inspection} of rendered keyframe previews. Unless otherwise specified, we set $T=5.04$\,s ($121$ frames at $24$\,fps), $M=5$, $\tau_{\mathrm{par}}=0.20$, $\tau_{\mathrm{ser}}=0.60$, and $R=3$.

\section{Experiments}
\label{sec:exp}

\begin{table*}[t]
\centering
\caption{\textbf{Cross-shot consistency on ViMax-Bench.}
CC, IC, and GC denote cross-scene, intra-scene, and global ViCLIP feature similarity ($\uparrow$). ViMax-DeepSeek and WorldMax share the identical text, image, and video backbones. Best results are in \textbf{bold}, and second-best are \underline{underlined}.}
\label{tab:main}
\small
\setlength{\tabcolsep}{4pt}
\renewcommand{\arraystretch}{1.05}
\begin{tabular*}{\textwidth}{@{\extracolsep{\fill}}ll*{9}{c}@{}}
\toprule
& & \multicolumn{3}{c}{Medium} & \multicolumn{3}{c}{Long} & \multicolumn{3}{c}{Overall} \\
\cmidrule(lr){3-5}\cmidrule(lr){6-8}\cmidrule(lr){9-11}
Method & Video Backbone & CC $\uparrow$ & IC $\uparrow$ & GC $\uparrow$ & CC $\uparrow$ & IC $\uparrow$ & GC $\uparrow$ & CC $\uparrow$ & IC $\uparrow$ & GC $\uparrow$ \\
\midrule
Veo 3.1 \cite{veo} & Veo 3.1 & 0.5536 & 0.5640 & 0.5582 & 0.4687 & 0.4778 & 0.4704 & 0.4978 & 0.5074 & 0.5005 \\
Wan2.2 \cite{wan} & Wan2.2 & 0.4391 & 0.4462 & 0.4423 & 0.4187 & 0.4206 & 0.4188 & 0.4257 & 0.4294 & 0.4269 \\
MiniMax-H3 \cite{h3} & MiniMax-H3 & 0.5101 & 0.5218 & 0.5153 & 0.4955 & 0.5021 & 0.4965 & 0.5028 & 0.5120 & 0.5059 \\
\midrule
IC-LoRA \cite{iclora} & Wan2.2 & 0.5398 & 0.5713 & 0.5537 & 0.5015 & 0.5328 & 0.5087 & 0.5147 & 0.5460 & 0.5241 \\
StoryDiffusion \cite{storydiffusion} & Wan2.2 & 0.5606 & 0.5796 & 0.5691 & 0.5007 & 0.5195 & 0.5048 & 0.5212 & 0.5401 & 0.5269 \\
HoloCine \cite{holocine} & Wan2.2 & 0.5366 & 0.5892 & 0.5597 & 0.4940 & 0.5565 & 0.5080 & 0.5098 & 0.5686 & 0.5272 \\
\midrule
MovieAgent \cite{movieagent} & Veo 3.1 & 0.4761 & 0.5340 & 0.5016 & 0.4410 & 0.5086 & 0.4560 & 0.4530 & 0.5174 & 0.4716 \\
AniMaker \cite{animaker} & Veo 3.1 & 0.5523 & 0.6014 & 0.5737 & 0.4771 & 0.5224 & 0.4875 & 0.5030 & 0.5486 & 0.5167 \\

ViMax-Gemini \cite{vimax} & MiniMax-H3 & 0.6059 & 0.6015 & 0.6040 & 0.5679 & 0.5788 & 0.5699 & 0.5809 & 0.5865 & 0.5816 \\  

ViMax-DeepSeek \cite{vimax} & MiniMax-H3 & 0.6213 & 0.6332 & 0.6266 & 0.5770 & 0.5906 & 0.5798 & 0.5922 & 0.6052 & 0.5959 \\

\textbf{WorldMax (serial)} & MiniMax-H3 & \textbf{0.7050} & \textbf{0.7336} & \textbf{0.7178} & 0.6779 & \textbf{0.7347} & \underline{0.6924} & \underline{0.6872} & \textbf{0.7343} & \underline{0.7011} \\
\textbf{WorldMax (full parallel)} & MiniMax-H3 & 0.6777 & 0.6783 & 0.6781 & \underline{0.6840} & 0.6982 & 0.6872 & 0.6819 & 0.6914 & 0.6841 \\


\textbf{WorldMax (ours)} & MiniMax-H3  
&\underline{0.7031} & \underline{0.7253} & \underline{0.7131}
& \textbf{0.6846} & \underline{0.7321} & \textbf{0.6964}
&  \textbf{0.6910} & \underline{0.7298} & \textbf{0.7021}\\

\bottomrule
\end{tabular*}
\end{table*}

We evaluate cross-shot consistency against existing systems (Sec.~\ref{sec:main}), the cost and quality impact of our authoring contract skills (Sec.~\ref{sec:contract-cost}), human preference (Sec.~\ref{sec:human}), and dependency-wave scheduling efficiency (Sec.~\ref{sec:sched}).

\paragraph{Benchmark and baselines.}
We evaluate on \emph{ViMax-Bench} \cite{vimax}, comprising 35 multi-shot narratives categorized into \emph{Medium}, \emph{Long}, and \emph{Overall} splits. We compare against four baseline families: (i) shot-level video generators (Veo 3.1 \cite{veo}, Wan2.2 \cite{wan}, MiniMax-H3 \cite{h3}), (ii) keyframe-anchored pipelines (IC-LoRA \cite{iclora}, StoryDiffusion \cite{storydiffusion}), (iii) holistic multi-shot generation (HoloCine \cite{holocine}), and (iv) multi-agent frameworks (MovieAgent \cite{movieagent}, AniMaker \cite{animaker}, ViMax \cite{vimax}). For a controlled comparison on the MiniMax-H3 backbone, we evaluate ViMax under both its default stack (\emph{ViMax-Gemini}: Gemini-3.1-Flash planner + Nano Banana image generator) and our exact model stack (\emph{ViMax-DeepSeek}: DeepSeek-V4.1-Flash + Doubao-Seedream-5.0-Pro).

\paragraph{Metrics and implementation details.}
Following \cite{vimax}, \emph{consistency} is measured via ViCLIP \cite{internvid} shot-feature cosine similarity within the same scene (intra-scene, IC), across scenes (cross-scene, CC), and over all shot pairs (global, GC). \emph{Visual quality and narrative fidelity} are assessed through double-blind pairwise preference studies with both video-native VLM judges and human raters. Unless otherwise specified, we use $L_0$ cylindrical proxies (validated in Sec.~\ref{sec:proxy}) with $T=5.04$\,s, $M=5$, $\tau_{\mathrm{par}}=0.20$, $\tau_{\mathrm{ser}}=0.60$, and $R=3$.

\subsection{Comparison with Existing Systems}
\label{sec:main}

Table~\ref{tab:main} reports cross-shot consistency on ViMax-Bench. Because absolute ViCLIP similarity depends on the visual distribution of the underlying video generator, comparisons are most informative within the same video backbone. Across all prior methods, overall consistency remains below $0.60$ GC, and performance is consistently lower on Long stories than on Medium stories (e.g., StoryDiffusion drops from $0.5691$ to $0.5048$ GC, HoloCine from $0.5597$ to $0.5080$ GC, and the strongest baseline ViMax-DeepSeek from $0.6266$ to $0.5798$ GC).
Within the MiniMax-H3 backbone, ViMax-Gemini and ViMax-DeepSeek reach $0.5816$ and $0.5959$ Overall GC, respectively, serving as our strongest baselines. Holding the exact same text, image, and video stack as ViMax-DeepSeek fixed, \textbf{WorldMax} outperforms all baselines by a wide margin across every split and metric: it raises Medium GC from $0.6266$ to $0.7131$ ($+0.0865$), Long GC from $0.5798$ to $0.6964$ ($+0.1166$), Overall CC from $0.5922$ to $0.6910$ ($+0.0988$), Overall IC from $0.6052$ to $0.7298$ ($+0.1246$), and Overall GC from $0.5959$ to $0.7021$ ($+0.1062$). Moreover, the gap between Medium and Long GC is substantially smaller for WorldMax ($0.0167$) than for ViMax-DeepSeek ($0.0468$). This strongly demonstrates that WorldMax achieves superior performance in cross-shot consistency.

Comparing the bottom three rows of Table~\ref{tab:main} further isolates the effect of our visibility-based scheduling. Even without any cross-shot frame propagation, \emph{WorldMax (full parallel)} reaches $0.6841$ Overall GC ($+0.0882$ over ViMax-DeepSeek) and $0.6872$ Long GC ($+0.1074$), showing that the shared 3D world accounts for most of the improvement over prior systems, though its intra-scene consistency is lower than the anchored variants ($0.6914$ Overall IC). \emph{WorldMax (serial)} achieves the highest intra-scene consistency ($0.7343$ Overall IC and $0.7178$ Medium GC), while exhibiting slightly lower Long CC ($0.6779$) than both \emph{WorldMax (full parallel)} ($0.6840$) and \textbf{WorldMax} ($0.6846$). By retaining appearance anchors only across high-overlap cuts, \textbf{WorldMax} closely matches the intra-scene consistency of serial execution ($0.7298$ vs.\ $0.7343$ Overall IC) while achieving the highest Long CC ($0.6846$), Long GC ($0.6964$), Overall CC ($0.6910$), and Overall GC ($0.7021$).

\subsection{Impact of Agent Skills on Cost and Quality}
\label{sec:contract-cost}

Holding the screenplay, storyboard, coding LLM, and renderers fixed, we compare the underlying code-video model's \emph{native skills}---which construct articulated multi-part figures---against our \emph{contract skills} (Eq.~\ref{eq:channels}), which instantiate $L_0$ cylinders via a shared builder and audit the source against the blockout contract. Whereas the native arm expends code budget on fine geometry that video repainting ultimately discards, the contract arm reallocates this budget toward spatial layout, timing, and camera occlusion.

\begin{table}[tb]
\centering
\caption{\textbf{Impact of agent skills on (a) world-authoring cost and (b) downstream video quality} (order-consistent blind VLM preference across three shots).}
\label{tab:cost}
\footnotesize
\setlength{\tabcolsep}{3pt}
\begin{subtable}{\linewidth}
\centering
\caption{World-authoring cost.}
\label{tab:cost-a}
\begin{tabular*}{\linewidth}{@{\extracolsep{\fill}}lccc@{}}
\toprule
Metric & Native skills & Contract skills ($L_0$) & $\Delta$ \\
\midrule
Total time (min) & 72.6 & \textbf{41.6} & $-43\%$ \\
Input tokens (M) & 17.2 & \textbf{11.5} & $-33\%$ \\
Output tokens (k) & 412.0 & \textbf{277.8} & $-33\%$ \\
Generated code (LOC) & 1,303 & \textbf{965} & $-26\%$ \\
\bottomrule
\end{tabular*}
\end{subtable}

\vspace{4pt}
\begin{subtable}{\linewidth}
\centering
\caption{Blind VLM video preference (contract win rate).}
\label{tab:cost-b}
\begin{tabular*}{\linewidth}{@{\extracolsep{\fill}}lcccc@{}}
\toprule
Dimension & Gemini-3.6-F & Gemini-4-A & Qwen4-M & Pooled \\
\midrule
Physics & 4/6 & 4/6 & 6/6 & \textbf{78\%} \\
Semantic & 4/6 & 4/6 & 3/5 & \textbf{65\%} \\
Aesthetic & 4/6 & 4/6 & 4/4 & \textbf{75\%} \\
\bottomrule
\end{tabular*}
\end{subtable}
\end{table}

\begin{table*}[t]
\centering
\caption{Pairwise human preference. Majority-vote win rates (\%) for WorldMax in pairwise comparisons of cross-scene consistency (CSC), semantic following (SF), and aesthetic quality (AQ). Each story pair was independently evaluated by five human raters, with randomized left–right presentation. Results are grouped by story length.}
\label{tab:human}
\small
\setlength{\tabcolsep}{4pt}
\renewcommand{\arraystretch}{1.05}
\begin{tabular*}{\textwidth}{@{\extracolsep{\fill}}l*{12}{c}@{}}
\toprule
& \multicolumn{4}{c}{Medium} & \multicolumn{4}{c}{Long} & \multicolumn{4}{c}{Overall} \\
\cmidrule(lr){2-5}\cmidrule(lr){6-9}\cmidrule(lr){10-13}
Method & CSC & SF & AQ & Avg. & CSC & SF & AQ & Avg. & CSC & SF & AQ & Avg. \\
\midrule

ViMax \cite{vimax} 
& 37.5 & 37.5 & 45.8 & 40.3 & 30.4 & 41.3 & 39.1 & 37.0 & 32.9 & 40.0 & 41.4 & 38.1 \\
WorldMax           & 62.5 & 62.5 & 54.2 & 59.7 & 69.6 & 58.7 & 60.9 & 63.0 & 67.1 & 60.0 & 58.6 & 61.9 \\
\bottomrule
\end{tabular*}
\end{table*}

Contract skills cut total authoring time from 72.6 to 41.6\,min ($-43\%$) and both input and output tokens by $33\%$ (Table~\ref{tab:cost-a}) through two mechanisms. First, replacing articulated joint hierarchies with the shared cylinder builder reduces initial code volume by $26\%$ (from 1,303 to 965 LOC). Second, because the blockout contract is deterministically checkable, final verification shifts from a costly structural rebuild to a lightweight localized patch, reducing verification overhead by nearly an order of magnitude.


To test whether this leaner world compromises visual quality, three video-native VLMs, namely Gemini-3.6-Flash (3.6-F), Gemini-4-Argon (4-A), and Qwen4-Max-Preview (4-M), evaluate clip pairs in both A/B and B/A orders, retaining only order-consistent votes (Table~\ref{tab:cost-b}). Crucially, the contract arm wins across all judges and axes: $78\%$ on physical plausibility, $65\%$ on semantic following, and $75\%$ on aesthetic quality. Freeing the coder from fragile articulated meshes yields cleaner depth and occlusion cues for repainting. Per-shot votes, significance tests, and the comparison against a clip-level code-video baseline are provided in the supplementary material.

\subsection{Human Preference Evaluation}
\label{sec:human}


Following \cite{vimax}, we conduct a double-blind pairwise study with randomized left/right ordering. We recruit five independent evaluators with computer vision backgrounds to assess \emph{cross-scene consistency} (CSC), \emph{semantic following} (SF), and \emph{aesthetic quality} (AQ). To mitigate intra-rater variance and position bias, each evaluator independently assesses every story pair three times across separate passes with reshuffled placement, and the winner of each pair is determined by majority voting. Table~\ref{tab:human} shows that WorldMax achieved an overall average win rate of 61.9\% against ViMax. For "medium-length stories," WorldMax performed particularly well, with an average win rate of 59.7\%, with win
rates of 62.5\%, 62.5\%, and 54.2\% in CSC, SF, and AQ, respectively. For long stories, WorldMax
achieves a higher average win rate of 63.0\%, with
corresponding win rates of 69.6\%, 58.7\%, and 60.9\%.
These results indicate that WorldMax is consistently
preferred over ViMax across both story-length settings,
with particularly strong gains in cross-scene consistency
for long stories.

\begin{table}[tb]
\centering
\caption{Analysis of Scheduling Efficiency and Consistency.
Dependency depth \(L\) denotes the number of video generations along the longest dependency chain. Each main-shot or transition generation is assigned a unit cost of \(t_{\mathrm{gen}}=1\,\mathrm{s}\), making \(L\,t_{\mathrm{gen}}\) the idealized makespan under unlimited concurrency. Speedup is measured relative to Serial execution. Video calls report the total number of main-shot and transition generations, excluding retries.}
\label{tab:sched}
\footnotesize
\setlength{\tabcolsep}{3pt}
\begin{subtable}{\linewidth}
\centering
\label{tab:sched-a}
\begin{tabular*}{\linewidth}{@{\extracolsep{\fill}}lcccc@{}}
\toprule
Schedule & \begin{tabular}[c]{@{}c@{}}Dependency\\depth $L$\end{tabular}
& \begin{tabular}[c]{@{}c@{}}Speedup vs.\\Serial ($\times$)\end{tabular}
& \begin{tabular}[c]{@{}c@{}}Video\\calls\end{tabular} & GC \\
\midrule
Serial           & 12.57 & 1.00  & 12.57 & 0.7011  \\
Full parallel    & \textbf{1.00}  & \textbf{12.57} & 12.57 & 0.6841  \\
ViMax camera tree & 4.54 & 2.77  & 23.86 & 0.5816  \\
WorldMax (ours)  & 10.06 & 1.25  & 12.57 & \textbf{0.7021}  \\
\bottomrule
\end{tabular*}
\end{subtable}
\end{table}


\subsection{Scheduling Efficiency and Consistency Trade-off}
\label{sec:sched}

Table~\ref{tab:sched} compares dependency depth, generation workload, and visual consistency across all 35 benchmark stories (440 main shots; 12.57 per story).
For standardized offline analysis, we assign a unit cost of $t_{\mathrm{gen}}=1$\, to each video call, including main shots and transition clips but excluding retries and I/O overhead. Thus, a video-call DAG with depth $L$ has an idealized makespan of $L\,t_{\mathrm{gen}}$ under unlimited concurrency, while the total number of calls measures generation workload.
We compare WorldMax with ViMax and two topological bounds using the same WorldMax main shots: Serial, which retains all adjacent dependencies, and Full parallel, which removes them. 

\textbf{Dependency depth vs. generation workload.}
Compared with Serial execution, WorldMax reduces the
average dependency depth from 12.57 to 10.06, yielding
a 20.0\% reduction in the idealized makespan and a
1.25$\times$ speedup under unlimited concurrency.
Full parallel execution reaches the theoretical lower
bound of 1.00 level without increasing the generation
workload, but incurs a measurable consistency loss.
ViMax achieves a shallower dependency graph with an
average depth of 4.54 (2.77$\times$ speedup over Serial),
by introducing transition clips that allow child shots
to depend on generated transitions rather than completed
parent shots. However, this comes at the cost of
increasing the average number of video-generation calls
from 12.57 to 23.86 per story, corresponding to an
89.8\% increase over Serial execution. In contrast, WorldMax preserves the generation
workload of Serial execution while reducing the
average number of calls by 47.3\% relative to ViMax. These results highlight the trade-off
between dependency depth and generation workload:
WorldMax reduces generation overhead without introducing
additional transition clips.

\textbf{Visual consistency and retained dependencies.}
A free cut removes the adjacent dependency and resets
the wave index to zero (Eq.~8); consequently, graph
depth is determined by the longest consecutive
dependency chain. Location changes alone do not
guarantee a free cut, as recurring characters or props
may still induce sufficient overlap. All methods use
the same MiniMax-H3 checkpoint, making their GC scores
comparable at the system-pipeline level. WorldMax
achieves the highest mean GC of 0.7021, outperforming
ViMax and Full parallel by 0.1205 and 0.0180,
respectively, while closely matching Serial execution
(0.7011). Full parallel attains the minimum dependency
depth of 1.00 but underperforms Serial on 21 of 35
stories, with a mean GC difference of $-0.0170$.
ViMax achieves a 2.77$\times$ shallower dependency
graph than Serial, but requires approximately 1.90
times as many video-generation calls and exhibits a
lower GC of 0.5816. These results demonstrate that
WorldMax provides a favorable balance between
cross-shot consistency, dependency depth, and
generation workload.




\section{Conclusion}
We present WorldMax, a multi-agent framework for long-form video generation grounded in a persistent, executable 3D world, enabling explicit scene-state management beyond reliance on generated 2D frames. Through controlled diagnostic studies, we establish a complementary tri-channel conditioning strategy: coarse, real-scale cylindrical proxies encode geometric and kinematic constraints, scale-locked reference images convey detailed static appearance, and structured text prompts specify action semantics. Based on these findings, we develop specialized agent skills that reduce world-authoring time by 43\% while improving physical plausibility and aesthetic quality. Furthermore, WorldMax introduces a visibility-based scheduling strategy that derives shot dependencies from shared visible foreground entities, enabling low-overlap cuts to be generated in parallel while preserving appearance or temporal continuity across higher-overlap cuts through reference anchoring and sequential frame propagation. Experiments on ViMax-Bench demonstrate improved long-horizon consistency and higher human preference over ViMax, while reducing video-generation calls by 47.3\% without introducing additional transition clips.
\section*{LLM Usage Statement}
\label{sec:llm}

We used large language models (LLMs) as assistants in two stages of this work,
in both cases under the direction and supervision of the authors.
DeepSeek-V4.1-Flash served as a coding assistant while we implemented the
WorldMax codebase. The authors designed the system architecture, the agent
roles and skills, the scheduling algorithm, and the experimental protocols, and
specified each module before it was written; the LLM translated these
specifications into code. The authors reviewed, tested, and debugged all
resulting code and are responsible for its logic and correctness. This use is
separate from the role of DeepSeek-V4.1-Flash as a model inside the evaluated
system stack (Sec.~\ref{sec:exp}), which is part of the method and its
experimental setup.
After the authors completed the first draft, Gemini-4-Argon was used to polish
the language of the manuscript, including grammar, wording, and readability.
The structure and argumentation of the paper were determined by the authors,
and all experimental data, numbers, tables, and figures were produced and
verified by the authors. The separate use of Gemini-4-Argon as one of the VLM
judges in Sec.~\ref{sec:contract-cost} belongs to the evaluation protocol and
is unrelated to manuscript preparation.
No LLM is an author of this paper, and the authors take full responsibility for
its entire content.

{
    \small
    \bibliographystyle{ieeenat_fullname}
    \bibliography{main}

@String(CVPR= {IEEE Conf. Comput. Vis. Pattern Recog.})

@String(ICCV= {Int. Conf. Comput. Vis.})

@String(NIPS= {Adv. Neural Inform. Process. Syst.})

@String(ICLR = {Int. Conf. Learn. Represent.})

@String(ICML = {Int. Conf. Mach. Learn.})

@String(TOG= {ACM Trans. Graph.})

@misc{vimax,
  author = {Lingxuan Huang and Sizhe He and Hengji Zhou and Liqiang Nie and Lianghao Xia and Chao Huang},
  title = {{ViMax}: Agentic Video Generation},
  note = {arXiv:2606.07649},
  year = {2026}
}

@article{holocine,
  author = {Yihao Meng and Hao Ouyang and Yue Yu and Qiuyu Wang and Wen Wang and Ka Leong Cheng and Hanlin Wang and Yixuan Li and Cheng Chen and Yanhong Zeng and Yujun Shen and Huamin Qu},
  title = {{HoloCine}: Holistic Generation of Cinematic Multi-Shot Long Video Narratives},
  journal = {arXiv preprint arXiv:2510.20822},
  year = {2025}
}

@inproceedings{storydiffusion,
  author = {Yupeng Zhou and Daquan Zhou and Ming-Ming Cheng and Jiashi Feng and Qibin Hou},
  title = {{StoryDiffusion}: Consistent Self-Attention for Long-Range Image and Video Generation},
  booktitle = NIPS,
  year = {2024}
}

@article{iclora,
  author = {Lianghua Huang and Wei Wang and Zhi-Fan Wu and Yupeng Shi and Huanzhang Dou and Chen Liang and Yutong Feng and Yu Liu and Jingren Zhou},
  title = {In-Context {LoRA} for Diffusion Transformers},
  journal = {arXiv:2410.23775},
  year = {2024}
}

@article{storymem,
  author = {Kaiwen Zhang and Liming Jiang and Angtian Wang and Jacob Zhiyuan Fang and Tiancheng Zhi and Qing Yan and Hao Kang and Xin Lu and Xingang Pan},
  title = {{StoryMem}: Multi-Shot Long Video Storytelling with Memory},
  journal = {arXiv preprint arXiv:2512.19539},
  year = {2025}
}

@article{videomemory,
  author = {Jinsong Zhou and Yihua Du and Xinli Xu and Luozhou Wang and Zijie Zhuang and Yehang Zhang and Shuaibo Li and Xiaojun Hu and Bolan Su and Ying-Cong Chen},
  title = {{VideoMemory}: Toward Consistent Video Generation via Memory Integration},
  journal = {arXiv:2601.03655},
  year = {2026}
}

@article{stage,
  author = {Peixuan Zhang and Zijian Jia and Kaiqi Liu and Shuchen Weng and Si Li and Boxin Shi},
  title = {{STAGE}: Storyboard-Anchored Generation for Cinematic Multi-Shot Narrative},
  journal = {arXiv:2512.12372},
  year = {2025}
}

@article{movieagent,
  author = {Weijia Wu and Zeyu Zhu and Mike Zheng Shou},
  title = {Automated Movie Generation via Multi-Agent {CoT} Planning},
  journal = {arXiv:2503.07314},
  year = {2025}
}

@inproceedings{animaker,
  author = {Haoyuan Shi and Yunxin Li and Xinyu Chen and Longyue Wang and Baotian Hu and Min Zhang},
  title = {{AniMaker}: Multi-Agent Animated Storytelling with {MCTS}-Driven Clip Generation},
  booktitle = {SIGGRAPH Asia},
  year = {2025}
}

@article{filmagent,
  author = {Zhenran Xu and Longyue Wang and Jifang Wang and Zhouyi Li and Senbao Shi and Xue Yang and Yiyu Wang and Baotian Hu and Jun Yu and Min Zhang},
  title = {{FilmAgent}: A Multi-Agent Framework for End-to-End Film Automation in Virtual 3D Spaces},
  journal = {arXiv:2501.12909},
  year = {2025}
}

@article{moviedreamer,
  author = {Canyu Zhao and Mingyu Liu and Wen Wang and Weihua Chen and Fan Wang and Hao Chen and Bo Zhang and Chunhua Shen},
  title = {{MovieDreamer}: Hierarchical Generation for Coherent Long Visual Sequences},
  journal = {arXiv:2407.16655},
  year = {2024}
}

@article{videodirectorgpt,
  author = {Han Lin and Abhay Zala and Jaemin Cho and Mohit Bansal},
  title = {{VideoDirectorGPT}: Consistent Multi-Scene Video Generation via {LLM}-Guided Planning},
  journal = {arXiv:2309.15091},
  year = {2023}
}

@article{filmaster,
  author = {Kaiyi Huang and Yukun Huang and Xintao Wang and Zinan Lin and Xuefei Ning and Pengfei Wan and Di Zhang and Yu Wang and Xihui Liu},
  title = {{FilMaster}: Bridging Cinematic Principles and Generative {AI} for Automated Film Generation},
  journal = {arXiv:2506.18899},
  year = {2025}
}

@article{mavis,
  author = {Qian Wang and Ziqi Huang and Ruoxi Jia and Paul E. Debevec and Ning Yu},
  title = {{MAViS}: A Multi-Agent Framework for Long-Sequence Video Storytelling},
  journal = {arXiv:2508.08487},
  year = {2025}
}

@article{videoauteur,
  author = {Junfei Xiao and Feng Cheng and Lu Qi and Liangke Gui and Jiepeng Cen and Zhibei Ma and Alan Yuille and Lu Jiang},
  title = {{VideoAuteur}: Towards Long Narrative Video Generation},
  journal = {arXiv:2501.06173},
  year = {2025}
}

@article{storyagent,
  author = {Panwen Hu and Jin Jiang and Jianqi Chen and Mingfei Han and Shengcai Liao and Xiaojun Chang and Xiaodan Liang},
  title = {{StoryAgent}: Customized Storytelling Video Generation via Multi-Agent Collaboration},
  journal = {arXiv:2411.04925},
  year = {2024}
}

@inproceedings{streamingt2v,
  author = {Roberto Henschel and Levon Khachatryan and Daniil Hayrapetyan and Hayk Poghosyan and Vahram Tadevosyan and Zhangyang Wang and Shant Navasardyan and Humphrey Shi},
  title = {{StreamingT2V}: Consistent, Dynamic, and Extendable Long Video Generation from Text},
  booktitle = CVPR,
  year = {2025}
}

@article{freelong,
  author = {Yu Lu and Yuanzhi Liang and Linchao Zhu and Yi Yang},
  title = {{FreeLong}: Training-Free Long Video Generation with {SpectralBlend} Temporal Attention},
  journal = {arXiv:2407.19918},
  year = {2024}
}

@article{seine,
  author = {Xinyuan Chen and Yaohui Wang and Lingjun Zhang and Shaobin Zhuang and Xin Ma and Jiashuo Yu and Yali Wang and Dahua Lin and Yu Qiao and Ziwei Liu},
  title = {{SEINE}: Short-to-Long Video Diffusion Model for Generative Transition and Prediction},
  journal = {arXiv:2310.20700},
  year = {2023}
}

@article{consist,
  author = {Yoad Tewel and Omri Kaduri and Rinon Gal and Yoni Kasten and Lior Wolf and Gal Chechik and Yuval Atzmon},
  title = {Training-Free Consistent Text-to-Image Generation},
  journal = TOG,
  volume = {43},
  pages = {1--18},
  year = {2024}
}

@article{wan,
  author = {{Team Wan}},
  title = {Wan: Open and Advanced Large-Scale Video Generative Models},
  journal = {arXiv:2503.20314},
  year = {2025}
}

@misc{veo,
  author = {{Google DeepMind}},
  title = {Veo: A Generative Video Model},
  year = {2024}
}

@techreport{sora,
  author = {{OpenAI}},
  title = {Video Generation Models as World Simulators},
  institution = {OpenAI},
  year = {2024}
}

@article{seedance,
  author = {{Team Seedance} and others},
  title = {{Seedance} 2.0: Advancing Video Generation for World Complexity},
  journal = {arXiv:2604.14148},
  year = {2026}
}

@inproceedings{internvid,
  author = {Yi Wang and Yinan He and Yizhuo Li and Kunchang Li and Jiashuo Yu and Xin Ma and Xinhao Li and Guo Chen and Xinyuan Chen and Yaohui Wang and Conghui He and Ping Luo and Ziwei Liu and Yali Wang and Limin Wang and Yu Qiao},
  title = {{InternVid}: A Large-Scale Video-Text Dataset for Multimodal Understanding and Generation},
  booktitle = ICLR,
  year = {2024}
}

@inproceedings{controlnet,
  author = {Lvmin Zhang and Anyi Rao and Maneesh Agrawala},
  title = {Adding Conditional Control to Text-to-Image Diffusion Models},
  booktitle = ICCV,
  year = {2023}
}

@article{cameractrl,
  author = {Hao He and Yinghao Xu and Yuwei Guo and Gordon Wetzstein and Bo Dai and Hongsheng Li and Ceyuan Yang},
  title = {{CameraCtrl}: Enabling Camera Control for Text-to-Video Generation},
  journal = {arXiv:2404.02101},
  year = {2024}
}

@inproceedings{motionctrl,
  author = {Zhouxia Wang and Ziyang Yuan and Xintao Wang and Tianshui Chen and Menghan Xia and Ping Luo and Ying Shan},
  title = {{MotionCtrl}: A Unified and Flexible Motion Controller for Video Generation},
  booktitle = {SIGGRAPH},
  year = {2024}
}

@article{epipolar,
  author = {Orest Kupyn and Th{\'e}o Uscidda and Marta Tintore Gazulla and Fabian Manhardt and Federico Tombari and Christian Rupprecht},
  title = {Epipolar Geometry Improves Video Generation Models},
  journal = {arXiv:2510.21615},
  year = {2025}
}

@inproceedings{scenecraft,
  author = {Ziniu Hu and Ahnaf Tahmid Ardin and Yoonho Lee and Qiuyi Zhang and Kai-Wei Chang and Yizhou Sun},
  title = {{SceneCraft}: An {LLM} Agent for Synthesizing 3D Scenes as Blender Code},
  booktitle = ICML,
  year = {2024}
}

@misc{cvm,
  author = {{Code Video Model Team}},
  title = {Code Video Model: Conditioning Video Generation on Code},
  howpublished = {\url{https://code-video-model.github.io/}},
  year = {2026}
}

@misc{cwm,
  author = {{Meta}},
  title = {{CWM}: An Open-Weights {LLM} for Research on Code Generation with World Models},
  note = {arXiv:2510.02387},
  year = {2025}
}

@misc{h3,
  author = {{MiniMax}},
  title = {{MiniMax-H3}: A Reference-to-Video Backbone},
  howpublished = {\url{https://huggingface.co/MiniMaxAI/MiniMax-H3}},
  year = {2026}
}
}
\newif\ifworldmaxsuppl
\ifdefined\maketitlesupplementary\else
  \worldmaxsuppltrue
  \documentclass[10pt,twocolumn,letterpaper]{article}
  \usepackage[review]{cvpr}
  
  \definecolor{cvprblue}{rgb}{0.21,0.49,0.74}
  \usepackage[pagebackref,breaklinks,colorlinks,
              allcolors=cvprblue]{hyperref}
  \def\confName{CVPR}
  \def\confYear{2027}
  \begin{document}
\fi

\clearpage
\appendix  
\setcounter{page}{11}

\twocolumn[
  \centering
  \Large
  \textbf{Appendix}\\
  \vspace{1.0em}
]

\section{Agent Skills}
\label{sec:skills-supp}

The agent skills translate the empirical findings of the diagnostic ablation study in the main paper into actionable guidelines for the multi-agent pipeline. Each rule is grounded in a measured effect from our controlled study, assigning cinematic attributes primarily to their most effective conditioning channel—the blockout proxy $P_i$, the scale-locked reference package $R_i$, or the structured text prompt $x_i$ (as well as coordinated interfaces such as $P_i{+}x_i$ for driven props)—to minimize redundant modeling effort on details that another channel conveys or that diffusion denoising tends to overwrite. \Cref{tab:skill-rules} maps each design rule to its corresponding skill, target channel, and empirical motivation. Because key structural constraints are formulated as deterministically verifiable conditions (\eg, real-scale $L_0$ cylinders, flat-colored bounding primitives, and a subject height ratio within $[0.98,1.10]$), the pipeline's closed-loop verification can audit compliance automatically. Corresponding to the three skill modules described in the main paper, the World Coder's instructions are organized into two phase-specific files (\emph{Blockout} for per-shot proxy staging and \emph{World Continuity} for global scene construction), alongside the \emph{Scale-Locked Reference} skill for the Reference Assets Agent and the \emph{Semantic Storyboard} skill for the Storyboard Agent.

\begin{table*}[t]
\centering
\caption{\textbf{From diagnostic evidence to agent skill rules.} Each row summarizes a core guideline in the skill specifications below, the skill module that enforces it, the primary conditioning channel it serves, and the controlled ablation finding from the main paper that motivates it.}
\label{tab:skill-rules}
\footnotesize
\setlength{\tabcolsep}{4pt}
\renewcommand{\arraystretch}{1.1}
\begin{tabular}{@{}p{0.31\textwidth}p{0.15\textwidth}cp{0.42\textwidth}@{}}
\toprule
Rule & Skill & Channel & Empirical Motivation \\
\midrule
Interpolate 3D root trajectories, including motion along the camera depth axis
& Blockout & $P$
& $S_1$: depth correlation $r_y=-0.01$ without proxy vs.\ $0.98$ with $L_0$; foot error $0.30$ vs.\ $0.02$ \\
Align motion onsets and pauses to the global timeline
& Blockout & $P$
& $S_2$: delayed walk fails to initiate without proxy; onset at $2.90$\,s with $L_0$ (ground truth $2.62$\,s) \\
Compute camera paths; preserve 3D occlusion order of crossing subjects
& Blockout & $P$
& $C_1$: camera amplitude $1.15$ without proxy vs.\ $0.94$ with $L_0$; $R_1$: two-subject correlation $0.81$ vs.\ $1.00$ \\
Represent characters as real-scale $L_0$ cylinders without articulated limbs or rigs
& Blockout & $P$
& $L_0$ performs on par with the articulated block figure $L_2$ across all evaluated kinematic metrics \\
Model sets with flat-colored primitives rather than fine textures or ornamental meshes
& Blockout, Scale-Lock & $R$
& $O_1, O_2$: intricate static appearance achieves $100\%$ pass rate across all proxy conditions via $R_i$ \\
Omit limb gestures in code; specify hand, arm, head, and facial actions in text
& Blockout, Storyboard & $x$
& $F_2$: $0\%$ pass rate under a generic prompt even when $L_2$ swings an arm; $100\%$ with an explicit prompt \\
Animate driven-prop bounding boxes; bind action verbs and objects in text
& Blockout, Storyboard & $P{+}x$
& $F_1$: $0\%$ ($L_0$) vs.\ $67\%$ ($L_2$ with prop box) under a generic prompt; $100\%$ when paired with explicit verb-object text \\
Lock repainted subjects to projected cylinder boxes (height ratio $[0.98,1.10]$) and foot contact
& Scale-Lock & $R{\leftrightarrow}P$
& Clip divergence drops from $34.7\%$ ($17/49$) with unlocked references to $0.0\%$ ($0/58$) with scale-locked references \\
Delegate numerical kinematic parameters to code rather than prose prompts
& Storyboard & $P$
& $S_1, S_2$: numerically explicit text prompts alone fail to enforce depth recession and delayed motion onset \\
Include explicit stillness cues for stationary cameras and subjects
& Storyboard & $x$
& Mitigates spontaneous camera drift and unintended subject motion in stationary shots \\
Maintain non-overlapping locations, switchable states, and read-only world snapshots during staging
& World Continuity & $W$
& Preserves cross-shot spatial layout and temporal state progression across the shared 3D environment \\
\bottomrule
\end{tabular}

\end{table*}

The four skill specifications are reproduced below, with long lines wrapped to fit the column width.

\fvset{fontsize=\scriptsize, frame=single, framesep=4pt, breaklines,
  breaksymbolleft={}, breakindent=1.5em}

\paragraph{Blockout Skill (World Coder).}
\begin{Verbatim}
---
name: blockout
description: Blockout proxy authoring for the World Coder. Specifies which spatiotemporal quantities should be computed in code (3D root trajectories and depth, motion onsets and pauses, camera extrinsics and crossings, driven props) and which should be geometrically abstracted (L0 cylinder characters, flat-colored primitives, no limb gestures). Read before writing shot staging code.
tools: ["read"]
---

# SKILL: Blockout Proxy Authoring (World Coder Agent)

## Objective
Write executable Three.js scene modules and shot staging code to render the blockout proxy P_i. Your goal is to encode accurate spatiotemporal constraints with minimal geometric complexity.

## 1. Mandatory Computed Quantities (Encode in Code)
- **3D Root Trajectories & Depth**: Explicitly interpolate (x, y, z) ground-plane paths for moving subjects, particularly motion along the camera depth axis (receding or approaching).
- **Motion Onsets & Pauses**: Align action start and stop timestamps with the global timeline Sigma(t) (e.g., remain stationary during [0, t_0] and initiate movement at t = t_0).
- **Camera Extrinsics & Crossings**: Compute camera translation/rotation paths pi_i(t) and preserve 3D occlusion ordering when multiple subjects cross paths.
- **Driven Props**: When a story beat requires an object to be lifted, carried, or displaced, animate the prop's 3D bounding primitive along its target trajectory.

## 2. Geometric Abstraction Guidelines (Avoid Over-Modeling)
- **L0 Character Proxies**: Represent each cast member as a real-scale vertical cylinder topped with a head sphere and a forward-facing nose indicator. Avoid constructing articulated limbs, joints, or skeletal rigs.
- **Frame-0 Pose & Scale Integrity**: At frame 0 of each window, place character cylinders at their designated ground marks, heights, and facing directions, as P_i(0) serves as the spatial canvas for reference synthesis.
- **Flat-Colored Scene Primitives**: Model architectural layouts, occlusion pillars, and static furniture using flat-colored bounding primitives. Avoid procedural textures, fine surface meshes, or ornamental geometry (detailed static appearance is provided via R_i).
- **No Local Limb Gestures**: Do not animate arm waving, hand gestures, or facial expressions in code (local action semantics are specified via text prompt x_i).
\end{Verbatim}

\paragraph{World Continuity Skill (World Coder).}
\begin{Verbatim}
---
name: world-continuity
description: Global scene management for multi-shot films. Establishes a persistent 3D world with non-overlapping locations, switchable environmental states, registered spatial marks and cameras, and read-only world snapshots during shot staging. Read before constructing or revising the world.
tools: ["read"]
---

# SKILL: World Continuity (Long-Form World Management)

## Objective
Construct and maintain a persistent, executable 3D world W = (M, L, C, E, Sigma) shared across all shots of the film, ensuring consistent spatial layout, metric scale, and state evolution across cuts.

## 1. Non-Overlapping Locations & Metric Scale
- **Disjoint Spatial Regions**: Assign each location in L to its own non-overlapping region of world space so that recurring scenes can be revisited from new viewpoints without coordinate conflicts.
- **Fixed Architectural Layout**: Keep structural walls, doors, and static furniture fixed throughout the film. Construct all required locations during the world-building phase prior to shot staging.
- **Real-World Metric Scale**: Author all geometry in meters using character heights and prop dimensions from the entity registry E, preventing scale discrepancies from propagating into rendered proxies and references.

## 2. State-Driven Story Progression
- **Switchable Scene States**: Represent narrative changes to the environment (e.g., an emptied shelf, scattered debris, opened doors) as visibility toggles or material updates exposed through `setState(state_id)` rather than ad-hoc per-shot geometry edits.
- **Temporal Lighting Schedule**: Implement the lighting and time-of-day transitions declared in the state schedule Sigma(t) via `setTimeOfDay(label)` to maintain coherent illumination across consecutive shots.

## 3. Registered Marks and Cameras
- **Semantic Standing Marks**: Register named standing coordinates in L (e.g., `door_entry`, `desk_front`) so that shots stage characters against shared world references rather than raw coordinates.
- **Registered Camera Rigs**: Register named camera configurations in C (position, look-at target, and field of view), including an `establishing` view that frames all standing marks within each location without cropping subject ground contact.

## 4. Read-Only World Snapshots & Cross-Cut Continuity
- **Isolated Shot Staging**: During per-shot staging (`MODE: shot`), treat the base world modules M as read-only. If a shot requires an unmodeled auxiliary object, register it via an incremental patch module (`patch.json`) so subsequent shots inherit a consistent scene state.
- **Pose & Camera Hand-Off**: Across continuous same-location cuts, initialize character positions and facing directions from the terminal state of the preceding shot; for angle changes at the same narrative timestamp, update only the active camera while preserving subject poses.
\end{Verbatim}

\paragraph{Scale-Locked Reference Skill (Reference Assets Agent).}
\begin{Verbatim}
---
name: scale-lock
description: Scale-Locked Reference Synthesis skill for the Reference Assets Agent. Synthesizes the canonical asset library and window-specific reference images, restoring detailed static appearance omitted by the blockout proxy while preserving 3D spatial grounding. Read before synthesizing reference images.
tools: ["read"]
---

# SKILL: Scale-Locked Reference Synthesis (Reference Assets Agent)

## Objective
Synthesize the canonical asset library Lib(W) and window-specific reference packages R_i = {Paint(P_i(0), Lib(W)), Sheets_i(Lib(W))}. Your goal is to supply detailed static appearance omitted by the blockout proxy while maintaining 3D spatial alignment.

## 1. Static Appearance Synthesis
- **Character Identity & Wardrobe**: Render facial structure, hairstyle, and detailed garment textures (e.g., embroidery, fur, armor, accessories) consistently from the canonical views in Lib(W).
- **Materiality & Set Dressing**: Transform flat-colored proxy primitives into photorealistic architectural surfaces, lighting atmospheres, and detailed static props.
- **Minimizing Proxy Leakage**: Thoroughly repaint over cylinder silhouettes and flat-shaded blockout surfaces to prevent synthetic primitive artifacts from leaking into R_i.

## 2. Geometric & Scale Alignment (Interface Contract)
- **Frame-0 Spatial Grounding**: Generate the starting reference frame conditioned on P_i(0), preserving the rendered camera perspective, occlusion order, and subject facing direction.
- **Bounding-Box Scale-Locking**: Align each repainted subject's 2D bounding box with the projected bounding box of its corresponding cylinder in P_i(0), enforcing a subject height ratio within [0.98, 1.10].
- **Foot-Contact Preservation**: Anchor each subject's feet to the ground contact coordinates of the cylinder base in P_i(0) (within 3% image height tolerance), avoiding portrait-scale inflation for distant subjects.
\end{Verbatim}

\paragraph{Semantic Storyboard Skill (Storyboard Agent).}
\begin{Verbatim}
---
name: semantic-prompt
description: World-Grounded Storyboard & Semantic Prompting skill for the Storyboard Agent. Grounds shot staging on registered world entities and specifies high-level and local action semantics in text prompts. Read before authoring storyboard beats.
tools: ["read"]
---

# SKILL: World-Grounded Storyboard & Semantic Prompting (Storyboard Agent)

## Objective
Stage screenplay beats onto the executable world's registered entities and author window-level text prompts x_i. Your goal is to bind narrative actions to world coordinates while specifying the semantic and local motions assigned to the text channel.

## 1. Action Semantics & Local Gesture Specification (Include in x_i)
- **Local Limb & Facial Gestures**: Explicitly describe key hand, arm, head, and facial actions (e.g., waving a hand, pointing, nodding, raising a glass). Because coarse L0 proxies act over early denoising steps and omit articulated limbs, the diffusion generator relies primarily on x_i to synthesize fine local gestures.
- **Action Verbs & Object Interactions**: Articulate high-level body transitions (e.g., turning around, sitting down) and explicit verb-object bindings whenever a subject interacts with a driven prop (e.g., "reaches out and lifts the teacup from the table").
- **Stillness Cues**: When a shot calls for a stationary camera or a motionless subject, include explicit static camera descriptors and stillness cues in x_i to discourage spontaneous camera drift during denoising.

## 2. World-Grounded Staging & Channel Coordination
- **Closed-Set Entity Binding**: Stage every shot by referencing registered world entities (valid camera IDs in C, spatial marks in L, and environmental states in Sigma(t)), ensuring that shot compositions align with the geometry registered in world.json.
- **Channel Division of Labor**: Delegate quantitative kinematic targets (3D depth paths, exact pause-to-walk onset timestamps, and multi-subject crossing trajectories) to structured parameters for the World Coder to render into P_i, keeping prose prompts x_i focused on clear semantic descriptions.
\end{Verbatim}

\section{Visibility-Based Scheduling Algorithm}
\label{sec:sched-supp}

\Cref{alg:schedule} presents the pseudocode for our visibility-based dependency scheduler. Prior to invoking the video generator, the scheduler evaluates foreground entity overlap across every shot boundary in the executable 3D world, partitions shots into topological execution waves, and dispatches waves sequentially while executing all shots within the same wave concurrently.

\begin{algorithm}[t]
\caption{Visibility-based dependency scheduling and execution.}
\label{alg:schedule}
\footnotesize
\begin{algorithmic}[1]
\Require shots $s_1,\dots,s_N$ staged in $W$ with proxies $P_k$, initial references $R^0_k$, prompts $x_k$; boundary sample count $M$; presence ratio $\rho$; thresholds $\tau_{\mathrm{par}}<\tau_{\mathrm{ser}}$
\Ensure cut modes $m(b_k)$, execution waves $\{W_\ell\}$, assembled film $V$
\Statex \textbf{Phase 1: evaluate boundary overlap in the 3D world}
\For{$k=1,\dots,N$}
  \State $\mathcal{E}^{+}_k\gets\Call{Present}{s_k,I^{+}_k}$;\quad
         $\mathcal{E}^{-}_k\gets\Call{Present}{s_k,I^{-}_k}$
\EndFor
\For{$k=1,\dots,N-1$} \Comment{cut $b_k=(s_k,s_{k+1})$}
  \If{visibility of $\mathcal{E}^{-}_k$ or $\mathcal{E}^{+}_{k+1}$ cannot be queried}
    \State $m(b_k)\gets\textsf{anchor}$ \Comment{conservative ordered fallback}
  \Else
    \State $O(b_k)\gets\frac{\sum_{e\in\mathcal{E}^{-}_k\cap\mathcal{E}^{+}_{k+1}}w(e)}{\sum_{e\in\mathcal{E}^{-}_k\cup\mathcal{E}^{+}_{k+1}}w(e)}$
    \State $m(b_k)\gets\textsc{Mode}\bigl(O(b_k)\bigr)$ \Comment{$\textsf{parallel}, \textsf{anchor}$, or $\textsf{serial}$}
  \EndIf
\EndFor
\Statex \textbf{Phase 2: assign topological execution waves}
\State $L(s_1)\gets0$
\For{$k=2,\dots,N$}
  \State $L(s_k)\gets L(s_{k-1})+1$ \textbf{if} $m(b_{k-1})\neq\textsf{parallel}$
         \textbf{else} $0$
\EndFor
\State $W_\ell\gets\{s_k: L(s_k)=\ell\}$ for $\ell=0,\dots,\max_k L(s_k)$
\Statex \textbf{Phase 3: synthesize shots wave by wave}
\For{$\ell=0,\dots,\max_k L(s_k)$}
  \ForAll{$s_k\in W_\ell$ \textbf{concurrently}}
    \State $R_k\gets R^0_k$
    \If{$k>1$ \textbf{and} $m(b_{k-1})\neq\textsf{parallel}$}
      \State $A_k\gets\textsc{LastFrame}(V_{k-1})$ \Comment{$s_{k-1}\in W_{\ell-1}$ completed}
      \State $R_k\gets\{A_k\}\cup R^0_k$
      \State $x_k\gets x_k\oplus\textsc{Role}\bigl(m(b_{k-1})\bigr)$
    \EndIf
    \State $V_k\gets G(P_k,R_k,x_k)$ \Comment{intra-shot windows run sequentially}
  \EndFor
\EndFor
\State \Return $V\gets\textsc{Concat}(V_1,\dots,V_N)$
\Statex
\Function{Present}{$s,I$}
  \State $t_1,\dots,t_M\gets$ uniformly spaced timestamps over interval $I$
  \State query $v_s(e,t_j)$ and $\alpha_s(e,t_j)$ from the Three.js runtime, $\forall e\in\mathcal{E}$
  \State \Return $\{e\in\mathcal{E}:\frac{1}{M}\sum_{j=1}^M v_s(e,t_j)\ge\rho\}$
\EndFunction
\end{algorithmic}
\end{algorithm}

\begin{table*}[t]
\centering
\caption{\textbf{Per-shot VLM preference breakdown for the agent skill study.} C denotes wins for our contract skills ($L_0$) over native skills ($L_2$) out of order-consistent decided evaluations (2 repeats per shot, each tested in both A/B and B/A presentation orders). Split evaluations (where A/B and B/A orders disagree) are reported separately and excluded from the decided tally.}
\label{tab:skill-shot}
\footnotesize
\setlength{\tabcolsep}{5pt}
\begin{tabular}{@{}llcccccc@{}}
\toprule
& & \multicolumn{2}{c}{Gemini-3.6-Flash} & \multicolumn{2}{c}{Gemini-4-Argon} & \multicolumn{2}{c}{Qwen4-Max-Preview} \\
\cmidrule(lr){3-4}\cmidrule(lr){5-6}\cmidrule(lr){7-8}
Evaluation Axis & Shot & C / Decided & Split & C / Decided & Split & C / Decided & Split \\
\midrule
Physical plausibility & Shot 1 & 2/2 & 0 & 2/2 & 0 & 2/2 & 0 \\
 & Shot 2 & 0/2 & 0 & 0/2 & 0 & 2/2 & 0 \\
 & Shot 3 & 2/2 & 0 & 2/2 & 0 & 2/2 & 0 \\
\midrule
Semantic following & Shot 1 & 2/2 & 0 & 2/2 & 0 & 2/2 & 0 \\
 & Shot 2 & 0/2 & 0 & 0/2 & 0 & 0/2 & 0 \\
 & Shot 3 & 2/2 & 0 & 2/2 & 0 & 1/1 & 1 \\
\midrule
Aesthetic quality & Shot 1 & 2/2 & 0 & 2/2 & 0 & 2/2 & 0 \\
 & Shot 2 & 0/2 & 0 & 0/2 & 0 & 0/0 & 2 \\
 & Shot 3 & 2/2 & 0 & 2/2 & 0 & 2/2 & 0 \\
\bottomrule
\end{tabular}

\end{table*}

\paragraph{Implementation details.}
Here $I^{+}_k$ and $I^{-}_k$ denote the first and final second of shot $s_k$, each sampled at $M=5$ uniform timestamps; with $\rho=0.20$, an entity is marked present if it is unoccluded ($v_s(e,t_j)=1$) in at least one boundary sample. The prominence weight in the weighted Jaccard index is defined as $w(e)=c_{\kappa(e)}\bigl(1+\ln(1+20\,\bar\alpha(e))\bigr)$, where $\bar\alpha(e)$ is the maximum projected bounding-box screen coverage of entity $e$ across the two boundary intervals and the category weights are set to $c_{\textsf{chr}}=3$, $c_{\textsf{prop}}=2$, $c_{\textsf{str}}=1$, and $c_{\textsf{loc}}=0.5$. For ordered cuts ($m(b_{k-1})\in\{\textsf{anchor},\textsf{serial}\}$), the operator $\textsc{Role}(\cdot)$ appends mode-specific conditioning instructions to $x_k$: at a $\textsf{serial}$ cut it instructs the opening frame to continue directly from $A_k$, whereas at an $\textsf{anchor}$ cut it uses $A_k$ solely as an appearance reference so that $s_k$ retains its own intended camera framing. For multi-window shots, $A_k$ is attached to the opening window of $s_k$, and subsequent windows within $s_k$ continue sequentially from the preceding window's last frame.

\paragraph{Scheduling properties.}
Every ordered shot $s_k$ is assigned to wave $L(s_k)=L(s_{k-1})+1$, guaranteeing that its predecessor $V_{k-1}$ has finished synthesis before wave $W_{L(s_k)}$ begins. Because the resulting dependency graph is a collection of disjoint linear chains and Phase~2 places each shot at its earliest feasible topological level, the total number of waves $L = 1 + \max_k L(s_k)$ equals the length of the longest dependency chain—achieving the theoretical minimum depth for any schedule respecting the same dependencies under unlimited concurrency. Under a bounded concurrency limit of $K$ parallel workers, $L$ waves, and $N$ total video-generation calls, the makespan $T$ (in units of $t_{\mathrm{gen}}$) satisfies Graham's list-scheduling bound:
\begin{equation}
  \max\left(\frac{N}{K},\, L\right) \le T \le \frac{N}{K} + \left(1 - \frac{1}{K}\right)L.
\end{equation}
Consequently, practical latency depends on both the critical-path depth $L$ and the total call count $N$; unlike camera-tree transition methods, WorldMax preserves $N$ equal to the number of film windows without generating intermediate bridging clips. The schedule is computed deterministically before video synthesis using $2NM$ lightweight raycasting queries in the Three.js runtime. If entity visibility cannot be resolved for a boundary, the scheduler defaults to a conservative ordered dependency ($\textsf{anchor}$) rather than risking inconsistency via parallel execution.

\section{Additional Experimental Results}
\label{sec:results-supp}

\paragraph{Agent skill study: per-shot breakdown and statistical analysis.}
In the controlled agent skill ablation in the main paper (30\,s three-shot film with window duration $T=10$\,s per shot, matching the motivating example in the main paper), each video-native VLM judge evaluates paired clips (10\,s, 480p, audio removed) generated under native skills versus our contract skills. To control for position bias, every pair is evaluated in both A/B and B/A orders across two independent repeats per shot, and only order-consistent preferences are counted as decided votes. \Cref{tab:skill-shot} reports the per-shot breakdown across the three judges (indexing shots as Shots 1--3 for consistency with the main paper), and \Cref{tab:skill-sig} summarizes the pooled win rates alongside 95\% Wilson score confidence intervals and exact two-sided binomial $p$-values against a 50\% null hypothesis. Because the controlled study spans three shots ($16\text{--}18$ decided evaluations per axis) and two of the judges belong to the Gemini model family, these exact binomial tests have limited statistical power and should be interpreted as descriptive indicators complementing the aggregate efficiency gains.

\begin{table}[!ht]
\centering
\caption{\textbf{Pooled contract-skill win rates and descriptive statistics.} Votes are pooled across three VLM judges and three 10\,s shots, with exact two-sided binomial tests against a $50\%$ chance baseline.}
\label{tab:skill-sig}
\footnotesize
\setlength{\tabcolsep}{3.5pt}
\begin{tabular}{@{}lccccc@{}}
\toprule
Axis & Wins & Decided & Win Rate & 95\% Wilson CI & Exact $p$ \\
\midrule
Physics & 14 & 18 & 77.8\% & [54.8\%, 91.0\%] & 0.031 \\
Semantic & 11 & 17 & 64.7\% & [41.3\%, 82.7\%] & 0.332 \\
Aesthetic & 12 & 16 & 75.0\% & [50.5\%, 89.8\%] & 0.077 \\
\bottomrule
\end{tabular}

\end{table}

\section{Discussion and Limitations}
\label{sec:discussion-supp}

\paragraph{Benchmark scope and premise-to-film authoring.}
ViMax-Bench provides a fixed, pre-written shot list for each narrative to standardize cross-method comparisons. In our benchmark evaluation, both ViMax and WorldMax consume these pre-defined shot lists directly; consequently, WorldMax's Script Writer does not author the plot chain from scratch, and the World Coder retrofits a shared 3D world to shot descriptions that were originally written without explicit 3D spatial continuity in mind. In open-ended production from a short creative premise, WorldMax's Script Writer and World Coder jointly design the locations, marks, and camera rigs before shots are decomposed. Evaluating on fixed external shot lists therefore serves as a conservative stress test of our persistent world representation.

\paragraph{Scope of automated consistency metrics.}
Standard cross-shot consistency metrics based on ViCLIP cosine similarity compress each shot into a single global embedding. While effective for measuring coarse visual similarity, global feature embeddings do not directly evaluate 3D perspective depth, foot-ground contact, multi-subject occlusion ordering, or motion onset timing—attributes that we evaluate explicitly in the diagnostic study of the main paper. Moreover, global feature similarity does not distinguish unintentional appearance drift from scripted narrative evolution: a film that transitions across environmental states in $\Sigma(t)$ (\eg, from daylight to nightfall or across distinct rooms) naturally exhibits lower raw feature similarity across scenes. Combining ViCLIP metrics with controlled geometric diagnostics as well as human and VLM preference evaluations provides a more complete assessment of long-form filmmaking quality.

\paragraph{Modularity across video backbones.}
WorldMax interfaces with the underlying video generator through a clean conditioning contract requiring early-step proxy guidance, multi-image reference conditioning, and text prompts. Fine-grained photorealism, surface contact physics, and subtle facial expressions remain governed by the capacity of the video diffusion backbone, while WorldMax provides consistent 3D spatial structure, scale-locked appearance references, and dependency-aware scheduling. Consequently, advances in reference-to-video foundation models can be integrated directly without modifying the world representation, agent skills, or scheduling algorithm.

\paragraph{Future directions.}
Grounded in an executable 3D world, several extensions follow naturally:
(i)~\emph{Adaptive proxy conditioning:} Under our tri-channel division of labor, temporal proxy videos $P_i$ are primarily beneficial for shots involving 3D trajectories, depth recession, or camera travel, whereas static close-ups and reaction inserts involve minimal 3D kinematic variation. Because the world stores exact camera paths $\pi_i(t)$ and subject trajectories $a_i(t)$, the pipeline can automatically identify low-motion shots and synthesize them from $R_i$ and $x_i$ alone (retaining $P_i(0)$ only to ground the reference image), or adaptively tune the proxy denoising step ratio per shot.
(ii)~\emph{Asynchronous chain dispatch:} Because the visibility dependency graph decomposes into disjoint chains, individual chains can be dispatched asynchronously as soon as their immediate predecessor finishes rather than synchronizing at global wave barriers; furthermore, $\textsf{anchor}$ boundaries that require only character identity preservation could draw references directly from $\mathrm{Lib}(W)$ to further compress critical-path depth.
(iii)~\emph{Interactive editing and episodic reuse:} Modifying a single shot's staging in $W$ requires regenerating only the downstream remainder of its local dependency chain, while the persistent world $W$ and canonical asset library $\mathrm{Lib}(W)$ can be reused across multiple episodes of a long-running series.

\ifworldmaxsuppl
  \end{document}
\fi
\end{document}